\documentclass{article}
\PassOptionsToPackage{numbers, compress}{natbib}
\usepackage{iclr2027_conference,times}

\iclrfinalcopy
\PassOptionsToPackage{hyperfootnotes=false}{hyperref}
\usepackage{graphicx} \graphicspath{{figures/}}
\usepackage{amsmath,amssymb,mathabx,mathtools,amsthm,nicefrac}
\usepackage[pagebackref,breaklinks,colorlinks]{hyperref}
\usepackage[capitalise,nameinlink]{cleveref}
\usepackage[skip=3pt,font=small]{subcaption}
\usepackage[skip=3pt,font=small]{caption}
\usepackage{acronym}
\usepackage{wrapfig}
\usepackage[dvipsnames,svgnames,x11names,table]{xcolor}
\usepackage{enumerate}
\usepackage{xspace}
\usepackage[misc]{ifsym}
\usepackage{titletoc}
\usepackage{verbatim,fancyvrb,listings}
\usepackage{booktabs,tabularx,colortbl,multirow,multicol,array,makecell,tabularray}
\usepackage{siunitx}

\lstdefinestyle{vicpy}{%
  language=Python,
  basicstyle=\ttfamily\scriptsize,
  keywordstyle=\color{NavyBlue}\bfseries,
  commentstyle=\color{ForestGreen!60!black}\itshape,
  stringstyle=\color{BrickRed},
  showstringspaces=false,
  columns=fullflexible,
  breaklines=true,
  frame=single,
  framesep=4pt,
  rulecolor=\color{black!25},
  aboveskip=4pt, belowskip=2pt,
  morekeywords={rfft2,irfft2,chunk},
}
\crefname{lstlisting}{Listing}{Listings}
\Crefname{lstlisting}{Listing}{Listings}

\makeatletter
\DeclareRobustCommand\onedot{\futurelet\@let@token\@onedot}
\def\@onedot{\ifx\@let@token.\else.\null\fi\xspace}

\makeatother

\makeatletter
\renewcommand{\paragraph}{\@startsection{paragraph}{4}{\z@}{\z@}{-1em}{\normalsize\bf}}
\makeatother
\theoremstyle{plain}
\newtheorem{theorem}{Theorem}

\theoremstyle{definition}

\newtheorem{remark}{Remark}
\crefname{theorem}{Theorem}{Theorems}
\Crefname{theorem}{Theorem}{Theorems}
\crefname{corollary}{Corollary}{Corollaries}
\Crefname{corollary}{Corollary}{Corollaries}
\crefname{proposition}{Proposition}{Propositions}
\Crefname{proposition}{Proposition}{Propositions}
\crefname{observation}{Observation}{Observations}
\Crefname{observation}{Observation}{Observations}
\crefname{remark}{Remark}{Remarks}
\Crefname{remark}{Remark}{Remarks}

\acrodef{cv}[CV]{Computer Vision}
\acrodef{nlp}[NLP]{Natural Language Processing}
\acrodef{vit}[ViT]{Vision Transformer}
\acrodef{vim}[ViM]{Vision Mamba}
\acrodef{flops}[FLOPs]{floating-point operations}
\acrodef{fft}[FFT]{fast Fourier transform}
\newcommand{\method}{Fluxer\xspace}
\newcommand{\model}{ViF\xspace}
\newcommand{\modelfull}{Vision Fluxer\xspace}
\acrodef{cpe}[CPE]{Conditional Position Encoding}
\acrodef{cnn}[CNN]{Convolutional Neural Network}
\acrodef{dgc}[DGC]{Dynamic Global Convolution}
\acrodef{fno}[FNO]{Fourier Neural Operator}
\acrodef{llm}[LLM]{Large Language Model}

\definecolor{PaperLink}{HTML}{244F70}
\hypersetup{
    allcolors=PaperLink,
    pdftitle={Vision Fluxer with Dynamic Global Receptive Field},
    pdfauthor={Chenheng Xu, Dan Wu, Ying Nian Wu, Yixin Zhu}
}

\title{\modelfull with Dynamic Global \\ Receptive Field}

\author{%
Chenheng Xu$^{1,2,3,4}$ \quad Dan Wu$^{3}$ \quad Ying Nian Wu$^{3,*}$ \quad Yixin Zhu$^{2,1,4,5,6,7,*}$ \\[3pt]
\small $^{1}$Institute for Artificial Intelligence, Peking University \\
\small $^{2}$School of Psychological and Cognitive Sciences, Peking University \\
\small $^{3}$Department of Statistics \& Data Science, University of California, Los Angeles \\
\small $^{4}$State Key Laboratory of General Artificial Intelligence, Peking University \\
\small $^{5}$Beijing Key Laboratory of Brain-Computer Interface and Mental Health Modulation \\
\small $^{6}$Embodied Intelligence Lab, PKU-Wuhan Institute for Artificial Intelligence \\
\small $^{7}$XSVision \\[2pt]
\small $^{*}$Corresponding authors\quad \texttt{ywu@stat.ucla.edu}, \texttt{yixin.zhu@pku.edu.cn}
}

\begin{document}

\begingroup
\setlength{\tabcolsep}{0pt}
\renewcommand{\arraystretch}{0.89}
\maketitle
\endgroup
\pagestyle{plain}
\raggedbottom

\begin{abstract}
A token mixer should provide a global receptive field and input-dependent mixing at tractable cost: convolution, with its local, static kernel, offers neither, and self-attention offers both at a cost quadratic in the number of tokens.
Frequency-domain convolution attains a global receptive field at $O(N\log N)$, but its filter is fixed after training.
Conditioning the filter pointwise on the input admits two constructions: the filter may be generated in frequency from the spectrum, or in space from the signal and then transformed. A linear generator cannot distinguish the two, and the choice between them has gone unexamined.
Here we show that once the generator is nonlinear the two constructions are no longer interchangeable, and adopt the spatial one: \method generates a full-resolution kernel as a pointwise projection of the input, so that the mixing amounts to a bilinear interaction between two nonlinear views of a single feature map.
Three separations position \method relative to static spectral filters, local convolution, and frequency-pointwise masks; our experiments bear most on the last: in the same backbone, a frequency-pointwise generator recovers only a small part of the gap between a static filter and \method on ImageNet-1K.
As a drop-in backbone, \modelfull~(\model) achieves the most favorable accuracy--compute trade-off among representative single-stream hierarchical backbones on classification, detection, and segmentation,
indicating that convolution, once equipped with a dynamic global kernel, constitutes a competitive foundation.
\end{abstract}

\section{Introduction}

\begin{wrapfigure}{R}{0.42\linewidth}
    \vspace{-9pt}
    \centering
    \includegraphics[width=\linewidth]{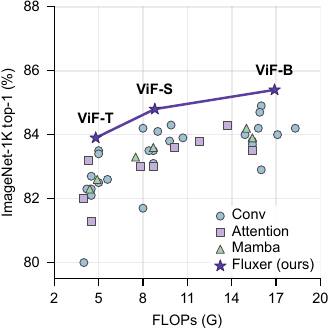}
    \caption{\textbf{ImageNet-1K accuracy and compute.} Each point represents one of the $45$ backbones in \cref{tab:classification} at $224\times224$. Among these models, none matches \model-T below $8.0$G FLOPs, $1.7$ times its budget, or reaches \model-B at any budget shown. Some models outside this comparison exceed \model-B.}
    \label{fig:pareto}
    \vspace{-8pt}
\end{wrapfigure}

A token mixer is expected to provide three properties at once: a \emph{global} receptive field, so that any location can influence any other; \emph{input-dependent} mixing, so that interactions follow image content rather than being fixed a priori; and \emph{low} cost, so that the operator remains practical at the resolutions dense prediction requires. Convolution, the classical choice, provides translation equivariance and linear cost but neither of the first two: its kernel is \emph{local} and \emph{static}. Self-attention \citep{vaswani2017attention,dosovitskiy2020vit} removes both limitations at once and has displaced convolution as the default mixer, at a cost quadratic in the number of tokens, which is prohibitive at high resolution.

Each sub-quadratic family recovers only part of what attention provides (\cref{sec:background}). The frequency-domain family comes closest: an element-wise product of spectra realizes a convolution whose kernel spans the entire image at $O(N\log N)$, but the filter is fixed after training. Conditioning the filter on the input supplies the remaining property, which AFF \citep{huang2023adaptive} and Orchid \citep{karami2024orchid} accomplish in different ways, and the resulting design space is organized along two axes: the domain in which the filter is generated, pointwise in frequency from the spectrum as in AFF, or pointwise in space from the signal and then transformed; and whether the kernel is rendered invariant to translation, as in Orchid, or left equivariant so that it can encode position. Orchid's choice on the second axis is deliberate. On the first, a linear generator cannot distinguish the two domains, and which domain the filter should be generated in has not been examined.

The question is substantive, because once the generator is nonlinear the two constructions are no longer interchangeable, in a sense that \cref{sec:background} makes precise. We introduce \method, a \ac{dgc} that generates its kernel in the spatial domain and leaves it equivariant: the kernel is a direct projection of the input feature map, refined only by a nonlinearity and a normalization, transformed, multiplied against the spectrum of the signal, and transformed back.\footnote{The name is for the kernel, which is in \emph{flux}: it is synthesized anew from every input rather than held fixed in a parameter tensor, so what convolves the signal changes with the signal. It is also a finite impulse response, with no poles to place and no recursion to unroll; one projection and a single transform produce it.} By the convolution theorem the result is exactly a circular convolution whose kernel spans the entire image and is \emph{generated on the fly}: global, dynamic, and $O(N\log N)$, without ever materializing an $N\times N$ affinity matrix. The mixing is a bilinear interaction between two nonlinear views of a single feature map, and because the kernel retains its phase it encodes position as well as content.

\Cref{sec:formulation} states three separations. No \emph{single} static spectral filter, under any parameterization, approximates even the simplest dynamic instance better than the zero operator, a degree argument that says nothing about deep static stacks. A stack of local convolutions at fixed resolution requires depth $\Omega(\sqrt{N}/r)$ to match the global aggregation performed by one \method layer. Finally, a spatially generated filter is not a pointwise function of the spectrum, so it is not contained in the frequency-pointwise class. A fourth result relates the operator to attention: at any fixed input it is a circulant member of the dynamic all-to-all family, the corner of attention occupied by a purely relative-position score.

The third separation is the one our experiments bear on most directly. Retraining the backbone with only its kernel branch replaced compares the generators directly: a frequency-pointwise generator recovers only $0.1$ point of the $0.7$-point gap between a static filter and \method on ImageNet-1K, and one that discards the phase stays $0.4$ below \method. Instantiated as a standard four-stage hierarchical backbone, \modelfull~(\model) lies on the accuracy--compute frontier of \cref{fig:pareto} and outperforms representative \acp{cnn}, \acp{vit}, and \acp{vim} on ImageNet-1K, COCO, and ADE20K at matched parameter and FLOPs budgets.

\section{Background}\label{sec:background}

\paragraph{Global token mixing.}
Self-attention \citep{vaswani2017attention,dosovitskiy2020vit} relates every pair of tokens with input-dependent weights at quadratic cost, and each cheaper alternative forgoes part of that: windowed and local attention \citep{liu2021swin,hassani2023neighborhood} bound the receptive field, linearized attention \citep{katharopoulos2020transformers} discards the softmax and with it some spatial selectivity, state-space models \citep{gu2023mamba,zhu2024vision,liu2024vmamba} attain linear time only by traversing the two-dimensional grid as a causal sequence, and large-kernel convolutions \citep{liu2022more,chen2024pelk,wang2022internimage} widen the field but remain local. Several of these do achieve global, input-conditioned mixing below quadratic cost; what none retains alongside it is a native two-dimensional convolutional structure, a single mixing operation defined on the grid the image occupies rather than on a scan order or a window. Recovering that structure at $O(N\log N)$ is what motivates the frequency domain.

\begin{figure}[t!]
    \centering
    \includegraphics[width=\linewidth]{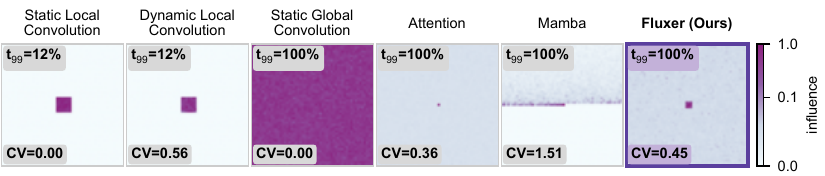}
    \caption{\textbf{Intrinsic single-layer receptive fields of six token mixers.} Reach and adaptivity are independent axes: making a local kernel dynamic does not enlarge its reach, and a scan makes that reach directional. Each mixer is randomly initialized and probed identically, with the center output back-propagated to the input and the per-pixel gradient magnitude plotted on a $\gamma=0.25$ scale so that the weak global fields remain visible. $t_{99}$ denotes the smallest centered square, as a fraction of the image width, that holds $99\%$ of the influence mass, and CV denotes the coefficient of variation of the map over $72$ inputs, which is exactly zero for an input-independent operator. The scan orders the two-dimensional grid causally, so the $49\%$ of tokens after the center in raster order have \emph{exactly} zero influence, which a centered-square statistic cannot register: the $t_{99}$ reported for the scan therefore overstates its reach.}
    \label{fig:erf}
\end{figure}

\paragraph{Where the filter comes from.}
By the convolution theorem, one element-wise product in the spectral domain realizes a full-resolution two-dimensional global convolution at $O(N\log N)$. The constructions built on this idea differ in a single respect: what the filter is a function of. For GFNet \citep{rao2021global}, FNet \citep{lee2021fnet}, and the \ac{fno} \citep{li2020fourier}, nothing: the filter is learned once and fixed. AFNO \citep{guibas2022adaptive}, the adaptive variant of the \ac{fno}, stands apart: it never multiplies its mask back against the spectrum it was computed from, so the layer is not a convolution with a generated kernel at all, and is not even circulant at a fixed input. AFF \citep{huang2023adaptive} restores that multiplication, which is precisely what makes the layer a convolution with a kernel as large as the feature map, but its mask reads one frequency at a time, $\mathbf{H}(\xi)=g_\xi(\hat{\mathbf{u}}(\xi))$, so no coefficient of the filter couples two frequencies. Orchid \citep{karami2024orchid} deliberately passes the squared magnitude of the transform: the kernel is thereby shift-\emph{invariant}, so it captures what the image contains but not where. Our kernel branch is a channel projection, a nonlinearity, and a normalization, all pointwise in space and involving no spatial convolution, so the kernel at displacement $\mathbf{r}$ \emph{is} the feature map at $\mathbf{r}$, recoded: the layer correlates the image against a pointwise recoding of itself. A spatial nonlinearity can therefore make a single filter coefficient depend on several input frequencies. For example, for the pointwise square $\mathbf{c}=\mathbf{u}^2$, the zero-frequency coefficient is $\hat{\mathbf{c}}(0)=N^{-1/2}\sum_{\eta}|\hat{\mathbf{u}}(\eta)|^2$ under the unitary transform. Two real inputs with the same nonzero mean and different energies give different outputs at this frequency, which a mask that reads only the mean cannot reproduce. The kernel also retains phase information about position. \Cref{fig:kswap} compares the two generation domains and tests the effect of discarding phase. Generating convolution weights from the input predates this line of work \citep{jia2016dynamic,yang2019condconv,chen2020dynamic,li2021involution}, but those kernels are $K\times K$ and applied on the grid. The nearest relative among the methods absent from our tables is DFFormer \citep{tatsunami2024fft}, whose filter is a softmax-weighted sum of learned frequency-domain filters with weights computed from the spatial mean of the input, so that every coefficient reads one global summary rather than its own frequency or the full map; the remainder vary the transform, take the product in space, or are ancestors of this construction \citep{yao2022wave,patro2023scattering,yang2022focalnet,guo2023visual,poli2023hyena,chi2020fast}.

\section{Formulation}\label{sec:formulation}

\paragraph{The operator.}
Given $\mathbf{X}\in\mathbb{R}^{H\times W\times C}$ with $N=HW$ tokens, a single linear projection produces a signal branch $\mathbf{u}$, a kernel branch $\mathbf{c}$, and a gate branch $\mathbf{z}$, each in $\mathbb{R}^{H\times W\times D}$ with $D=eC$. The branch refinement is a matter of architecture (\cref{sec:arch}); all long-range interaction takes place below.

Let $\mathcal{F}$ denote the orthonormal two-dimensional real \ac{fft}, taken on the $H\times W$ grid rather than on a flattened sequence so that the filter it induces is a genuine two-dimensional circular one, and $\mathcal{F}^{-1}$ its inverse. \method convolves the signal branch with the kernel branch, which by the convolution theorem is an element-wise product of spectra:
\begin{equation}
    \mathbf{y} \;=\; \mathbf{u}\circledast\mathbf{c}
    \;=\; \mathcal{F}^{-1}\!\big(\mathcal{F}(\mathbf{c})\odot\mathcal{F}(\mathbf{u})\big),
    \label{eq:vic}
\end{equation}
with $\odot$ element-wise, $\mathbf{H}:=\mathcal{F}(\mathbf{c})$ the induced spectral filter, and $\hat{\mathbf{v}}:=\mathcal{F}(\mathbf{v})$ below. Since $\mathcal{F}$ is unitary, $\circledast$ denotes throughout the \emph{unitarily normalized} circular convolution defined by the right-hand side, which is $N^{-1/2}$ times the textbook one. The gate branch then modulates the result, and a projection returns it to $C$ channels, $\mathbf{Y}=\mathbf{W}_o\,\mathrm{LN}(\mathbf{y}\odot\mathbf{z})$. The implementation adds a learnable per-channel $\mathbf{s}$ to $\mathbf{H}$, so that the layer computes $\mathbf{u}\circledast\mathbf{c}+\mathbf{s}\odot\mathbf{u}$; \cref{eq:vic} omits this term because a static filter represents it exactly. Making $\mathbf{c}$ input-independent recovers such a filter, and the contrast reduces to a single symbol: a $\hat{\mathbf{w}}$ fixed after training where \cref{eq:vic} places $\hat{\mathbf{c}}$.

\begin{wrapfigure}{r}{0.5\linewidth}
    \centering
    \includegraphics[width=\linewidth]{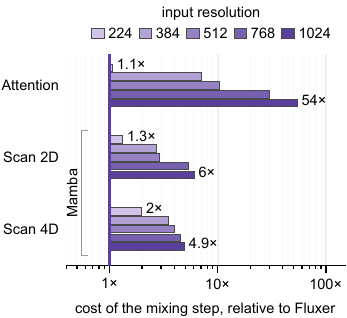}
    \caption{\textbf{Cost of the mixing step relative to ours, at five input resolutions.} Each operator shown is slower than ours at every resolution on this node, and the margin widens with resolution; at $224$ the order depends on the node. Each is timed at width $96$ and batch $1$ on one H100, in its own process, as the median of nine repeats, with the projections every mixer pays kept outside the timed region; transforms run in \texttt{float32}, scans and attention in \texttt{bfloat16}.}
    \label{fig:scaling}
    \vspace{-12pt}
\end{wrapfigure}

\paragraph{Complexity.}
Evaluating \cref{eq:vic} costs $O(NCD+ND\log N)$ in time and $O(ND)$ in memory, neither term quadratic in the token count. Both terms matter, and at recognition resolutions the first dominates: what the operator spends is the projection producing its three branches rather than the transform mixing them, which is why the wall-clock measurements of \cref{fig:resolution} do not follow the asymptotics. \Cref{fig:scaling} identifies where the transform begins to pay off.

\paragraph{Why dynamic.}
A static filter is the input-independent limit of \cref{eq:vic}, and our first theorem shows that this generalization is strict in the strongest sense: no static filter approximates even the simplest dynamic instance better than the zero operator does.

\begin{theorem}[Dynamic mixing is not approximable by static filters]
\label{thm:dynamic}
Let $\mathcal{S}$ be the class of static spectral filters, that is, maps $\mathbf{u}\mapsto\mathbf{w}\circledast\mathbf{u}$ with an input-independent kernel $\mathbf{w}$, and let $T_1(\mathbf{u})=\mathbf{u}\circledast\mathbf{u}$ be the operator that \cref{eq:vic} realizes when $\mathbf{c}=\mathbf{u}$. Then for the operator seminorm $\|T\|_B=\sup_{\|\mathbf{u}\|\le1}\|T(\mathbf{u})\|$,
\begin{equation}
    \inf_{T\in\mathcal{S}}\;\|T-T_1\|_B \;=\; \|T_1\|_B \;>\; 0,
    \label{eq:gap}
\end{equation}
attained at $T=0$. No static filter, under any kernel, any parameter count, and any spectral or implicit parameterization, approximates $T_1$ better than the zero operator.
\end{theorem}

\begin{proof}
For any $\mathbf{u}$ in the unit ball, the static filter gives opposite outputs at $\mathbf{u}$ and $-\mathbf{u}$, while $T_1$ gives the same output. The two error vectors therefore sum to $-2T_1(\mathbf{u})$, so at least one has norm at least $\|T_1(\mathbf{u})\|$. Taking the supremum proves the lower bound, and $T=0$ attains it.
\end{proof}

\begin{remark}[The implemented layer]
\label{rem:skip}
The layer computes $T_1'(\mathbf{u})=\mathbf{u}\circledast\mathbf{u}+\mathbf{s}\odot\mathbf{u}$ rather than $T_1$. The additional term is itself a static filter, a convolution with a scaled delta, so writing a candidate as $\mathbf{w}=\mathbf{s}\delta+\mathbf{w}'$ leaves the infimum at $\|T_1\|_B$, now attained at the pass-through rather than at zero: the static class absorbs that term exactly and none of the bilinear one. AFF and Orchid carry the same term. The bound concerns a single static filter. Its proof relies on odd symmetry, which need not hold for a nonlinear stack or for AFNO.
\end{remark}

\paragraph{Why global.}
\Cref{thm:dynamic} separates dynamic from static by degree. The second separation is between global and local, and turns on reach instead: a single layer that already sees the entire feature map, against a stack that must grow before it can reach across one.

\begin{theorem}[One global layer replaces $\Omega(S/r)$ local ones]
\label{thm:depth}
On an $S\times S$ feature map with $S\ge 2$ and $N=S^2$, let $M(\mathbf{u})=\mathrm{mean}(\mathbf{u})\mathbf{1}$, and let $\mathcal{A}_{\mathrm{loc}}(r,L)$ be the class of maps built from at most $L$ convolutions of odd kernel width $r>1$ at a \emph{fixed} resolution, interleaved with arbitrary pointwise operations. The mixing operation in \cref{eq:vic} realizes $M$ exactly in a single layer, whereas every $G\in\mathcal{A}_{\mathrm{loc}}(r,L)$ with $L(r-1)/2\le S/8$ satisfies $\|M-G\|_B\ge1/12$. Approximating $M$ within $1/12$ therefore requires depth $L>\tfrac{S}{4(r-1)}$, that is, $\Omega(\sqrt{N}/r)$, within the local class.
\end{theorem}

\begin{proof}
The constant kernel $N^{-1/2}\mathbf{1}$ in \cref{eq:vic} gives $M$. A local stack has radius at most $R=L(r-1)/2$. Compare $N^{-1/2}\mathbf{1}$ with an input equal to it on a strip of $\lceil S/2\rceil$ columns and zero elsewhere. Both lie in the unit ball. If $R\le S/8$, at least $N/4$ sites have their entire receptive field within the strip, so $G$ agrees on the two inputs there. Their means differ by at least $1/(3\sqrt{N})$. On those sites the two target maps thus differ in Euclidean norm by at least $1/6$, so one of the two errors is at least $1/12$.
\end{proof}

\begin{remark}[What \cref{thm:depth} does and does not settle]
\label{rem:reach}
The fixed resolution is what the bound is about, and the absence of downsampling from $\mathcal{A}_{\mathrm{loc}}$ is what makes it a statement about kernel width rather than about depth alone. A hierarchical backbone doubles the reach of a fixed-width kernel at every downsampling, covering the map in $O(\log S)$ layers, and the convolutional baselines of \cref{tab:classification} are all of that kind. \Cref{thm:depth} separates a stack at one resolution, which is the setting in which a single mixer layer is compared, rather than an entire backbone.
\end{remark}

\paragraph{Translation and position.}
At a fixed input, pairs of tokens with the same cyclic displacement share a mixing weight. Attention with purely relative position scores has the same circulant structure. A fixed kernel commutes with translations, but shifting the input here also shifts the kernel. Under circular boundary conditions, a shift by $v$ of both branches shifts their convolution by $2v$, since their Fourier phase factors multiply. The pass-through in \cref{rem:skip} shifts by $v$. Keeping the phase of the kernel preserves positional information at the cost of exact translation equivariance. The doubling identity assumes equivariant branches and need not hold at the zero-padded boundaries of the backbone.

\section{Architecture}\label{sec:arch}

\begin{figure}[t!]
    \centering
    \includegraphics[width=\linewidth]{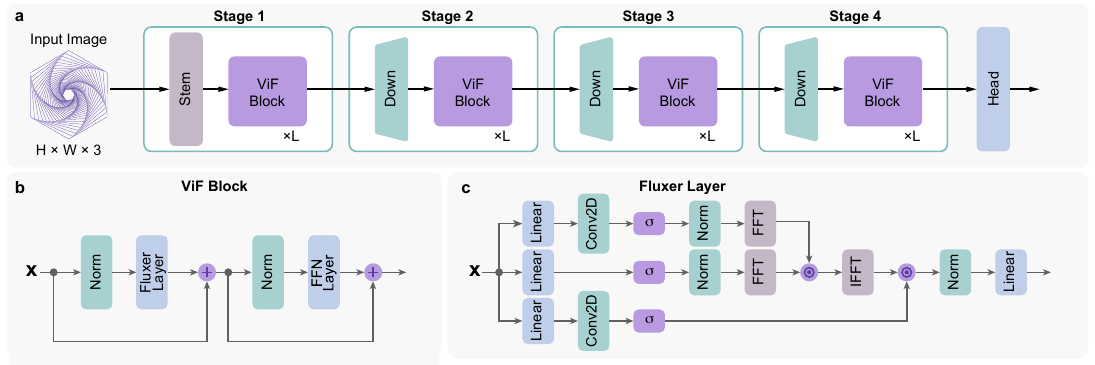}
    \caption{\textbf{Architecture of the \model backbone.} \model is an otherwise standard four-stage hierarchical backbone whose only non-standard component is the token mixer. \emph{a} An overlapped convolutional stem reduces the $H\times W\times3$ input to $H/4\times W/4\times C$, after which four stages each stack the number of \model blocks marked $\times L$ in the figure; stride-$2$ overlapped downsampling separates consecutive stages, halving the resolution and doubling the width at every transition. \emph{b} The \model block places the \method layer and a gated MLP in pre-normalized residual branches. \emph{c} Within the \method layer, a single linear projection yields the signal $\mathbf{u}$ (linear, depthwise convolution, SiLU, normalization), the kernel $\mathbf{c}$ (linear, SiLU, normalization), and the gate $\mathbf{z}$ (linear, depthwise convolution, SiLU), with the nonlinearity marked $\sigma$ in the figure. The signal and kernel spectra are multiplied element-wise, realizing \cref{eq:vic}, and the gate modulates the inverse transform before the output projection. The kernel is the one branch carrying no spatial convolution, a choice we argue for below.}
    \label{fig:schematic}
\end{figure}

\paragraph{Overview.}
\model follows the four-stage hierarchical design (\cref{fig:schematic}), consistent with established vision backbones \citep{liu2021swin,liu2022convnext,liu2024vmamba}. An input image $\mathbf{I}\in\mathbb{R}^{H\times W\times 3}$ is first mapped by an overlapped convolutional stem into a $\tfrac{H}{4}\times\tfrac{W}{4}\times C$ feature map, which then passes through four successive stages. Each stage stacks multiple \model blocks and is followed by a stride-$2$ downsampling layer, except for the final stage, so that the resolution is progressively halved and the channel width doubled, yielding a feature pyramid at strides $\{4,8,16,32\}$. A task-specific head processes the final feature map for downstream applications. The initial widths of \model-T/S/B are $72$, $84$, and $96$, respectively. Their four stages contain $(2,4,8,4)$, $(3,5,12,5)$, and $(3,5,16,5)$ blocks. The mixer expansion ratio $e$ is $1$ for \model-T/S and $2$ for \model-B.

\paragraph{Backbone design.}
The \model block is the fundamental building unit, composed of the \method operator and a gated convolutional MLP, each wrapped in a pre-normalized residual branch \citep{he2016deep}. The operator performs the global, dynamic token mixing of \cref{eq:vic}, while the MLP facilitates cross-channel information flow, consistent with the feed-forward blocks of classical \acp{vit}. A depthwise \ac{cpe} precedes both the operator and the MLP in order to inject local inductive bias \citep{guo2022cmt}, so that a block applies, each within its own residual branch, a \ac{cpe}, the pre-normalized \method operator, a second \ac{cpe}, and the pre-normalized MLP. Because the operator already supplies a global, position-aware receptive field, neither absolute positional embeddings nor relative-position biases are required. The stem and every inter-stage transition use overlapped $3\times3$ stride-$2$ convolutions rather than the non-overlapped ones of hierarchical \acp{vit} \citep{liu2021swin} and \acp{vim} \citep{liu2024vmamba}, which preserves spatial detail at each reduction in resolution \citep{hassani2023neighborhood,wu2021cvt}; the transition itself is an inverted bottleneck.

\paragraph{The three branches.}
The projection of \cref{sec:formulation} is followed by lightweight local refinement, and how that refinement is distributed across the branches is a design decision rather than an implementation detail. The signal branch carries a depthwise $3\times3$ convolution, a SiLU and a normalization and the gate branch the same convolution and nonlinearity without one, whereas the kernel branch carries the SiLU and the normalization but \emph{no} spatial convolution, since the depthwise convolution on the signal branch already provides the same refinement of the effective filter. Two consequences follow. First, the kernel remains a \emph{direct projection} of the input, so that the mixing is a bilinear interaction between two nonlinear views of a single feature map, which keeps the operator lightweight and allows the kernel to inherit the structure of the input. Second, bypassing the signal convolution at the probed layer increases the share of mixed-output energy above $0.25$ cycles per sample by a factor of $6.4$ at $14\times14$. At $56\times56$ and $28\times28$, the ratios are $0.7$ and $0.9$, respectively.

\begin{table}[t!]
    \centering
    \scriptsize
    \setlength{\tabcolsep}{3pt}
    \caption{\textbf{Image classification on ImageNet-1K at $224\times224$ resolution.} \model attains the best top-1 accuracy among the backbones compared, at all three scales. Within each scale, backbones are ordered by publication year and alphabetically within a year; a backbone is listed only when its authors report all three scales, so that every family appears at every scale. Type names the token mixer rather than the network, which is why \model is listed as a convolution: a dynamic global convolution is still one.}
    \label{tab:classification}
    \begin{tabular}[t]{cccccc}
        \toprule
        Method & Year & Type & \# P (M) & \# F (G) & Top-1 (\%) \\
        \midrule
        \multicolumn{6}{l}{\emph{Tiny}} \\
        RegNetY-4G & \citeyear{radosavovic2020designing} & Conv & 21 & 4.0 & 80.0 \\
        Swin-T & \citeyear{liu2021swin} & Attn & 28 & 4.5 & 81.3 \\
        ConvNeXt-T & \citeyear{liu2022convnext} & Conv & 29 & 4.5 & 82.1 \\
        FocalNet-T & \citeyear{yang2022focalnet} & Conv & 29 & 4.5 & 82.3 \\
        PVTv2-B2 & \citeyear{wang2022pvt} & Attn & 25 & 4.0 & 82.0 \\
        InternImage-T & \citeyear{wang2022internimage} & Conv & 30 & 5.0 & 83.5 \\
        NAT-T & \citeyear{hassani2023neighborhood} & Attn & 28 & 4.3 & 83.2 \\
        SLaK-T & \citeyear{liu2022more} & Conv & 24 & 5.0 & 82.5 \\
        InceptionNeXt-T & \citeyear{yu2023inceptionnext} & Conv & 28 & 4.2 & 82.3 \\
        MogaNet-S & \citeyear{li2023moganet} & Conv & 25 & 5.0 & 83.4 \\
        PeLK-T & \citeyear{chen2024pelk} & Conv & 29 & 5.6 & 82.6 \\
        VMamba-T & \citeyear{liu2024vmamba} & Mamba & 30 & 4.9 & 82.6 \\
        MambaOut-T & \citeyear{yu2024mambaout} & Conv & 27 & 4.5 & 82.7 \\
        MambaVision-T & \citeyear{hatamizadeh2025mambavision} & Mamba & 32 & 4.4 & 82.3 \\
        \model-T & -- & Conv & 29 & 4.8 & \textbf{83.9} \\
        \midrule
        \multicolumn{6}{l}{\emph{Small}} \\
        RegNetY-8G & \citeyear{radosavovic2020designing} & Conv & 39 & 8.0 & 81.7 \\
        Swin-S & \citeyear{liu2021swin} & Attn & 50 & 8.7 & 83.0 \\
        ConvNeXt-S & \citeyear{liu2022convnext} & Conv & 50 & 8.7 & 83.1 \\
        FocalNet-S & \citeyear{yang2022focalnet} & Conv & 50 & 8.7 & 83.5 \\
        PVTv2-B4 & \citeyear{wang2022pvt} & Attn & 63 & 10.1 & 83.6 \\
        InternImage-S & \citeyear{wang2022internimage} & Conv & 50 & 8.0 & 84.2 \\
        NAT-S & \citeyear{hassani2023neighborhood} & Attn & 51 & 7.8 & 83.0 \\
        \bottomrule
    \end{tabular}\hfill
    \begin{tabular}[t]{cccccc}
        \toprule
        Method & Year & Type & \# P (M) & \# F (G) & Top-1 (\%) \\
        \midrule
        SLaK-S & \citeyear{liu2022more} & Conv & 55 & 9.8 & 83.8 \\
        InceptionNeXt-S & \citeyear{yu2023inceptionnext} & Conv & 49 & 8.4 & 83.5 \\
        MogaNet-B & \citeyear{li2023moganet} & Conv & 44 & 9.9 & 84.3 \\
        PeLK-S & \citeyear{chen2024pelk} & Conv & 50 & 10.7 & 83.9 \\
        VMamba-S & \citeyear{liu2024vmamba} & Mamba & 50 & 8.7 & 83.6 \\
        MambaOut-S & \citeyear{yu2024mambaout} & Conv & 48 & 9.0 & 84.1 \\
        MambaVision-S & \citeyear{hatamizadeh2025mambavision} & Mamba & 50 & 7.5 & 83.3 \\
        \model-S & -- & Conv & 51 & 8.8 & \textbf{84.8} \\
        \midrule
        \multicolumn{6}{l}{\emph{Base}} \\
        RegNetY-16G & \citeyear{radosavovic2020designing} & Conv & 84 & 16.0 & 82.9 \\
        Swin-B & \citeyear{liu2021swin} & Attn & 88 & 15.4 & 83.5 \\
        ConvNeXt-B & \citeyear{liu2022convnext} & Conv & 89 & 15.4 & 83.8 \\
        FocalNet-B & \citeyear{yang2022focalnet} & Conv & 89 & 15.4 & 83.7 \\
        PVTv2-B5 & \citeyear{wang2022pvt} & Attn & 82 & 11.8 & 83.8 \\
        InternImage-B & \citeyear{wang2022internimage} & Conv & 97 & 16.0 & 84.9 \\
        NAT-B & \citeyear{hassani2023neighborhood} & Attn & 90 & 13.7 & 84.3 \\
        SLaK-B & \citeyear{liu2022more} & Conv & 95 & 17.1 & 84.0 \\
        InceptionNeXt-B & \citeyear{yu2023inceptionnext} & Conv & 87 & 14.9 & 84.0 \\
        MogaNet-L & \citeyear{li2023moganet} & Conv & 83 & 15.9 & 84.7 \\
        PeLK-B & \citeyear{chen2024pelk} & Conv & 89 & 18.3 & 84.2 \\
        VMamba-B & \citeyear{liu2024vmamba} & Mamba & 89 & 15.4 & 83.9 \\
        MambaOut-B & \citeyear{yu2024mambaout} & Conv & 85 & 15.8 & 84.2 \\
        MambaVision-B & \citeyear{hatamizadeh2025mambavision} & Mamba & 98 & 15.0 & 84.2 \\
        \model-B & -- & Conv & 99 & 16.9 & \textbf{85.4} \\
        \bottomrule
    \end{tabular}
\end{table}

\section{Experiments}

We evaluate \model as a general-purpose backbone on image classification, object detection and instance segmentation, and semantic segmentation using \model-T/S/B.

\subsection{Image Classification}

\paragraph{Settings.}
We train on ImageNet-1K~\citep{deng2009imagenet} following the protocol of prior work~\citep{liu2021swin,liu2024vmamba}. We train from scratch for $300$ epochs with AdamW, a batch size of $1024$, weight decay $0.05$, and a peak learning rate of $10^{-3}$ with $20$ warm-up epochs and cosine decay. We use MESA~\citep{du2022sharpness} with coefficients $1.0/1.5/2.0$ for \model-T/S/B and evaluate the exponential moving average of the weights with decay $0.9999$. We compare against three families, \acp{cnn}, \acp{vit}, and \acp{vim}, with the individual backbones and their sources listed in \cref{tab:classification}. A backbone enters the comparison only if its authors report all three scales, so that no family is present at one size and absent at another.

\paragraph{Results.}
As reported in \cref{tab:classification}, \model-T/S/B reach $83.9/84.8/85.4\%$ top-1 accuracy. \model-T surpasses Swin-T by $2.6$ points and VMamba-T by $1.3$ points, and the larger variants retain that lead over comparable backbones at matched parameter and FLOPs budgets. The static spectral filter that \cref{thm:dynamic} concerns is evaluated within our own architecture rather than across papers: the same backbone retrained with the filter made input-independent reaches $83.2$ at the tiny scale (\cref{fig:kswap}), $0.7$ below \model-T. A \ac{dgc} is therefore a competitive backbone operator across scales.

\subsection{Dense Prediction}

\paragraph{Settings.}
We fine-tune ImageNet-pretrained \model-T/S/B as backbones in Mask R-CNN~\citep{he2017mask} on COCO~\citep{lin2014microsoft} under the standard $1\times$ and $3\times$ schedules~\citep{liu2021swin} using MMDetection~\citep{chen2019mmdetection}, and in UPerNet~\citep{xiao2018unified} on ADE20K~\citep{zhou2019semantic} using MMSegmentation~\citep{mmseg2020}, reporting box and mask AP for the former and single- and multi-scale mIoU for the latter. We use AdamW and a batch size of $16$ for both tasks. Training lasts $12$ or $36$ epochs on COCO and $160$K iterations on ADE20K.

\paragraph{Results.}
\model improves box and mask AP over comparable backbones at similar computational cost under both schedules (\cref{tab:dense}), the sole exception being that \model-S ties MogaNet-B on box AP under the $3\times$ schedule while still leading it on mask AP, and it attains the best single- and multi-scale mIoU at every scale. The dynamic global receptive field of the operator therefore benefits localization and dense labeling as well as recognition. The detector budgets are close but not matched: \model-T costs $287$G against $262$--$271$G for the baselines, six to ten percent more, and the $0.6$ box AP over the strongest of them should be read against that difference.

\begin{table}[t!]
    \centering
    \scriptsize
    \setlength{\tabcolsep}{7pt}
    \caption{\textbf{Object detection and instance segmentation on COCO, and semantic segmentation on ADE20K.} \model leads on box AP, mask AP, and mIoU at every scale and under every protocol, tying MogaNet-B on box AP at the small scale under $3\times$. Detection uses Mask R-CNN~\citep{he2017mask} with FLOPs at $800\times1280$; segmentation uses UPerNet~\citep{xiao2018unified} for $160$K iterations with FLOPs at $512\times2048$. On detection, SS and MS refer to the scale augmentation of the $1\times$ and $3\times$ schedules; on segmentation, to single- and multi-scale testing. Missing entries are marked ``--''. Baseline values follow \citet{lou2025overlock} except for MambaOut and the segmentation results for ConvNeXt-B and VMamba-B, which come from the original papers.}
    \label{tab:dense}
    \begin{tabular}{ccccccccccc}
        \toprule
        & \multicolumn{6}{c}{Detection} & \multicolumn{4}{c}{Segmentation} \\
        \cmidrule(lr){2-7} \cmidrule(lr){8-11}
        \multirow{2}{*}{Method} & \multirow{2}{*}{\# F (G)} & \multirow{2}{*}{\# P (M)} & \multicolumn{2}{c}{$1\times$ SS} & \multicolumn{2}{c}{$3\times$ MS} & \multirow{2}{*}{\# F (G)} & \multirow{2}{*}{\# P (M)} & SS & MS \\
        \cmidrule(lr){4-5} \cmidrule(lr){6-7} \cmidrule(lr){10-11}
        & & & AP$^\text{b}\uparrow$ & AP$^\text{m}\uparrow$ & AP$^\text{b}\uparrow$ & AP$^\text{m}\uparrow$ & & & mIoU$\uparrow$ & mIoU$\uparrow$ \\
        \midrule
        Swin-T & 267 & 48 & 42.7 & 39.3 & 46.0 & 41.6 & 945 & 60 & 44.5 & 45.8 \\
        ConvNeXt-T & 262 & 48 & 44.2 & 40.1 & 46.2 & 41.7 & 939 & 60 & 46.0 & 46.7 \\
        FocalNet-T & 268 & 49 & 46.1 & 41.5 & 48.0 & 42.9 & 949 & 61 & 46.8 & 47.8 \\
        InternImage-T & 270 & 49 & 47.2 & 42.5 & 49.1 & 43.7 & 944 & 59 & 47.9 & 48.1 \\
        MogaNet-S & 272 & 45 & 46.7 & 42.2 & 48.5 & 43.1 & -- & -- & -- & -- \\
        NAT-T & -- & -- & -- & -- & -- & -- & 934 & 58 & 47.1 & 48.4 \\
        VMamba-T & 271 & 50 & 47.3 & 42.7 & 48.8 & 43.7 & 949 & 62 & 48.0 & 48.8 \\
        MambaOut-T & 262 & 43 & 45.1 & 41.0 & -- & -- & 938 & 54 & 47.4 & 48.6 \\
        \model-T & 287 & 49 & \textbf{47.9} & \textbf{43.1} & \textbf{49.2} & \textbf{43.9} & 963 & 60 & \textbf{49.2} & \textbf{49.8} \\
        \midrule
        Swin-S & 354 & 69 & 44.8 & 40.9 & 48.2 & 43.2 & 1038 & 81 & 47.6 & 49.5 \\
        ConvNeXt-S & 348 & 70 & 45.4 & 41.8 & 47.9 & 42.9 & 1027 & 82 & 48.7 & 49.6 \\
        FocalNet-S & 365 & 72 & 48.3 & 43.1 & 49.3 & 43.8 & 1044 & 84 & 49.1 & 50.1 \\
        InternImage-S & 340 & 69 & 47.8 & 43.3 & 49.7 & 44.5 & 1017 & 80 & 50.1 & 50.9 \\
        MogaNet-B & 373 & 63 & 47.9 & 43.2 & 50.3 & 44.4 & -- & -- & -- & -- \\
        NAT-S & -- & -- & -- & -- & -- & -- & 1071 & 82 & 48.0 & 49.5 \\
        VMamba-S & 384 & 70 & 48.7 & 43.7 & 49.9 & 44.2 & 1038 & 82 & 50.6 & 51.2 \\
        MambaOut-S & 354 & 65 & 47.4 & 42.7 & -- & -- & 1032 & 76 & 49.5 & 50.6 \\
        \model-S & 375 & 71 & \textbf{49.5} & \textbf{44.3} & \textbf{50.3} & \textbf{44.6} & 1054 & 83 & \textbf{50.8} & \textbf{51.4} \\
        \midrule
        Swin-B & 496 & 107 & 46.9 & 42.3 & 48.6 & 43.3 & 1188 & 121 & 48.1 & 49.7 \\
        ConvNeXt-B & 486 & 108 & 47.0 & 42.7 & 48.5 & 43.5 & 1170 & 122 & 49.1 & 49.9 \\
        FocalNet-B & 507 & 111 & 49.0 & 43.5 & 49.8 & 44.1 & 1192 & 126 & 50.5 & 51.4 \\
        InternImage-B & 501 & 115 & 48.8 & 44.0 & 50.3 & 44.8 & 1185 & 128 & 50.8 & 51.3 \\
        MogaNet-L & 495 & 102 & 49.4 & 44.1 & 50.5 & 44.5 & -- & -- & -- & -- \\
        NAT-B & -- & -- & -- & -- & -- & -- & 1137 & 123 & 48.5 & 49.7 \\
        VMamba-B & 485 & 108 & 49.2 & 43.9 & -- & -- & 1170 & 122 & 51.0 & 51.6 \\
        MambaOut-B & 495 & 100 & 47.4 & 43.0 & -- & -- & 1178 & 112 & 49.6 & 51.0 \\
        \model-B & 536 & 117 & \textbf{50.7} & \textbf{45.2} & \textbf{51.5} & \textbf{45.5} & 1220 & 129 & \textbf{51.2} & \textbf{52.0} \\
        \bottomrule
    \end{tabular}
\end{table}

\subsection{Analysis}

\paragraph{Receptive field.}
\Cref{fig:erf} visualizes the intrinsic receptive field of each mixer as the input-gradient support of a single layer. A static depthwise convolution reaches only its footprint ($t_{99}=12\%$), and generating that kernel per position from the input~\citep{li2021involution} leaves the reach exactly where it was, so input dependence alone confers no globality; a unidirectional scan~\citep{gu2023mamba} carries state arbitrarily far but orders the grid causally, so the $49\%$ of tokens after the center exert no influence on it. Only the static spectral filter, attention, and \method see the whole image, and of these only the latter two weight it dynamically. The probe is taken at initialization, which is the reach the operator has by construction; measured on trained networks instead~\citep{luo2016understanding}, \model-T, Swin-T, and ConvNeXt-T reach $t_{99}$ of $99.6$, $100.0$, and $99.6$ percent and are indistinguishable at every quantile we examined. Depth and downsampling give any backbone an effectively global field, which is why the comparison must be made one layer at a time.

\begin{figure}[t!]
    \centering
    \includegraphics[width=\linewidth]{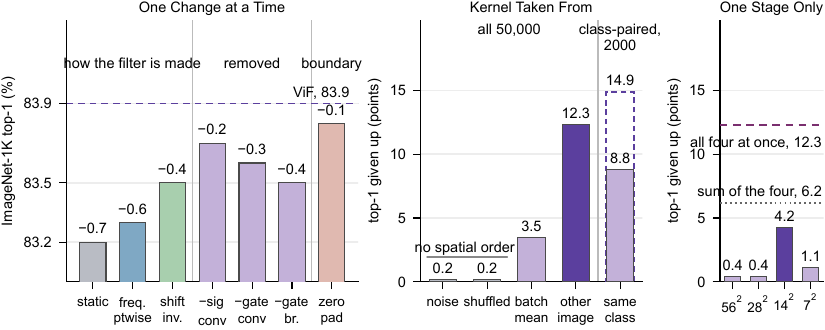}
    \caption{\textbf{Kernel-branch ablations and substitutions for \model-T on ImageNet-1K.} A frequency-pointwise generator recovers $0.1$ point of the $0.7$-point gap between a static filter and ours, and a phase-discarding one $0.3$ point. \emph{Left:} the model is retrained from scratch with one change at a time, first to how the per-image filter is produced, then to which component is removed, then to whether the convolution wraps; the dashed line is the full model. \emph{Middle} and \emph{right:} the trained model is evaluated with the kernel branch redirected and the signal and gate branches taken from the evaluated image, first with substitutes ordered by the structure they carry, then with the derangement confined to one stage. The middle panel reports points given up against the control of each evaluation set, all $50{,}000$ images left of the divider and a $2000$-image class-paired subset right of it, where a same-class kernel (filled) sits inside a random one (dashed).}
    \label{fig:kswap}
\end{figure}

\paragraph{Component ablation.}
The left panel of \cref{fig:kswap} retrains \model-T from scratch with one change at a time, holding everything outside the kernel branch fixed: stem, downsampling, position encodings, gated MLP, depths, widths, and recipe. A learned input-independent spectral filter reaches $83.2$. Making it input-dependent \emph{in the frequency domain}, as a mask computed pointwise from the spectrum after \citet{huang2023adaptive}, reaches $83.3$; \emph{in space} but shift-\emph{invariant}, after \citet{karami2024orchid}, $83.5$; in space and left equivariant, $83.9$. These variants differ in their inputs, capacity, and nonlinearities. The gaps therefore compare the generators as a whole. In particular, the frequency-pointwise one recovers $0.1$ point of the $0.7$-point gap, and the phase-discarding one stays $0.4$ below ours. The frequency-domain variant is not a static filter in disguise, since it multiplies its mask back against the spectrum it reads.

The component removals are smaller by comparison: the two depthwise convolutions cost $0.2$ and $0.3$ and the gate branch $0.4$, so the accuracy does not originate in the local operations feeding the spectral step. The static variant still reaches $83.2$, above ConvNeXt-T ($82.1$) and VMamba-T ($82.6$), so the surrounding architecture is competitive in its own right. The last bar addresses the boundary condition: retrained with the convolution made linear rather than circular, with both branches zero-padded to twice the grid and the result cropped back so that nothing wraps at any layer, the model reaches $83.8$, so the margin is not an artifact of the wrap-around.

\paragraph{Is the input dependence used?}
The kernel does vary with the input: over $72$ validation images the coefficient of variation of its magnitude is $0.39$, against exactly $0$ for a static filter. That holds by construction, however, and does not establish that the network relies on the variation. We therefore keep the signal and gate branches of one image and take the kernel branch from elsewhere, in every operator at once; \cref{fig:kswap} orders the substitutes by the structure each carries, and matching every image with its own kernel reproduces the reported top-1, which validates the probe. A kernel whose spatial arrangement is destroyed is nearly free: Gaussian noise matched to the kernel's own per-image, per-channel moments, and the kernel's own values spatially permuted, each cost two tenths of a point. The pass-through of \cref{rem:skip} may explain why, since the signal reaches the output whether or not the convolution it is mixed with is meaningful.

What is expensive is a kernel that is structured and wrong, and the cost rises with how wrong it is: the batch mean costs $3.5$ and a kernel from a random other image $12.3$, while on a class-paired subset a kernel from a same-class partner costs $8.8$ against $14.9$ for a random one, so the kernel carries class-level structure in addition to what is specific to the image. That $12.3$ measures interference from a wrong kernel, not the value of the right one. Deranging one stage at a time localizes the effect: the two high-resolution stages give up less than half a point each and the $14\times14$ stage alone $4.2$, and the per-stage costs sum to far less than deranging everything, so the mechanism compounds across depth. Retraining around the mechanism, in the left panel, costs a fraction of that: a design can be inexpensive to retrain around yet costly to remove, and this one is both.

\paragraph{Efficiency.}
\Cref{fig:scaling} times the mixing step alone, namely the attention product, the selective scan, and the transforms, with the projections every mixer pays kept outside the timed region, because at matched $d_{\mathrm{model}}$ those projections determine the ordering. What remains is the mechanism itself: over the last fourfold increase in tokens, \textsc{FlashAttention} grows $15.8\times$ and the scans $3.8$ to $6.4\times$, against $3.0\times$ for \method. We lead \textsc{FlashAttention} by $1.1\times$ at $224$ and $54\times$ at $1024$; the bidirectional scan of \citet{zhu2024vision} by $1.3\times$ and $6\times$; and the four-directional SS2D of \citet{liu2024vmamba} by $2\times$ and $4.9\times$. Only a \emph{single} raster scan, which no \ac{vim} runs, is cheaper, and only up to about $320^2$. At $224$, where ours is launch-bound, a second node reversed the first two. A static spectral filter runs at about $0.7$ of our latency from $512$ upward, which is the price of our second forward transform. We claim no advantage in memory.

\begin{figure}[t!]
    \centering
    \includegraphics[width=\linewidth]{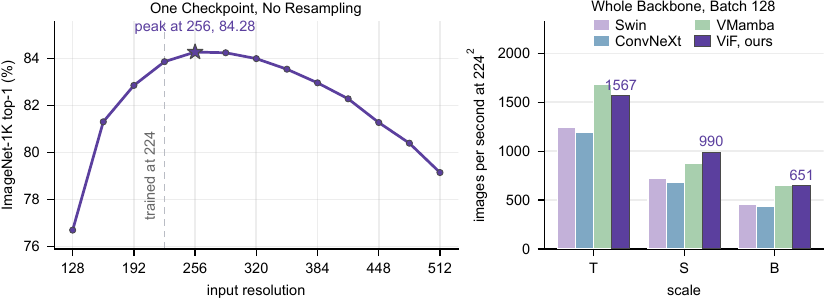}
    \caption{\textbf{Resolution transfer and whole-backbone throughput.} The $224$ checkpoint runs at every resolution from $128$ to $512$ without a parameter being changed, and at its training resolution it outruns ConvNeXt and Swin at every scale. \emph{Left:} ImageNet-1K top-1 for \model-T evaluated at every multiple of $32$, the total stride of the backbone, with no fine-tuning and no resampling of any weight; the maximum lies above the training resolution for the reason given in the text. \emph{Right:} whole-backbone throughput at $3\times224\times224$ with batch $128$, where every bar is our own measurement on one H100 under a single protocol, so that the four families are directly comparable. We use \texttt{bfloat16} and report the median of three passes, each with $20$ warm-up and $50$ timed iterations.}
    \label{fig:resolution}
\end{figure}

Matched FLOPs do not imply matched wall-clock time in either direction, so we time all four backbones ourselves under a single protocol (\cref{fig:resolution}). \model reaches $1567$, $990$, and $651$ images per second at the three scales, ahead of ConvNeXt and Swin by $26$ to $50$ percent throughout; VMamba is $8$ percent faster at the tiny scale, and \model is $13$ and $1$ percent faster at the two larger ones. This is the comparison to trust over the layer-level one, since it is the only setting in which the two are matched on parameters and FLOPs, and where a scan is faster than \model we say so. What the operator spends at this size is the projection producing its three branches rather than the transform, and the advantage of the transform is asymptotic in the token count, which is fixed here; the crossover against VMamba between the tiny and small scales comes from width and depth.

\paragraph{Transfer to an unseen resolution.}
The kernel is generated from whatever feature map arrives and transformed on the grid that map defines, so nothing in the operator is tied to the training resolution, whereas a static filter with one free parameter per grid frequency requires a resizing rule that changes the operator itself. The left panel of \cref{fig:resolution} evaluates \model-T at every multiple of $32$ from $128$ to $512$ with the $224$ checkpoint unchanged. The resolution sweep uses a size-dependent crop and gives $83.87\%$ at $224$, compared with $83.93\%$ under the standard classification protocol. Accuracy rises to $84.28$ at $256$ and falls to $76.70$ at $128$ and $79.15$ at $512$. The maximum above the training resolution is the train--test discrepancy of \citet{touvron2019fixres} and belongs to the protocol, whereas what belongs to the operator is that the curve exists at all without a weight being resampled. A fully convolutional backbone is resolution-agnostic for the same reason, so the property separates \method from static spectral filters and absolute position embeddings, but not from convolution.

\section{Conclusion}

We have asked in which domain an input-conditioned spectral filter should be generated, a question that a linear generator renders moot and a nonlinear one makes substantive, and answered it with \method, which generates its kernel in space as a pointwise projection of the input and applies it in frequency. The construction is a convolution in the strict sense, circulant at every fixed input, yet its kernel is global, generated on the fly, and free of the $N\times N$ affinity matrix that attention pays for. Three separations place it against static spectral filters, local convolution, and frequency-pointwise masks, and the experiments bear most on the third: in the same backbone, a frequency-pointwise generator recovers $0.1$ point of the gap between a static filter and \method, and a phase-discarding one stays $0.4$ below it.

As a backbone, \model attains the most favorable accuracy--compute trade-off among the single-stream hierarchical \acp{cnn}, \acp{vit}, and \acp{vim} compared, and its checkpoint runs at other resolutions without a weight being resampled. What convolution lacked, on this evidence, was not its structure but its kernel; given a dynamic global one, it remains a competitive foundation for visual representation at the scales we examine, and whether the margin persists under larger-scale pre-training is the question we leave open.

\subsection*{AI use statement}
\Acp{llm} were used during this project as coding and writing assistants, including to help draft and refactor experiment and analysis scripts, revise prose, and check the consistency of the manuscript with its tables and figures. The empirical results reported in this paper are based on experiment runs conducted and reviewed by the authors, with tables and figures generated primarily from recorded experimental outputs. Citations and \ac{llm}-assisted content were reviewed by the authors. The research questions, experimental design, evaluation choices, and interpretation of the results were determined by the authors, who take responsibility for the final content of the paper.

\subsection*{Ethics statement}
All authors have read and adhere to the ICLR Code of Ethics. This work involves no human subjects and collects no new data. ImageNet-1K, COCO, and ADE20K are public benchmarks, each used under the terms its maintainers set for research use. These datasets contain images of people. \method is a general-purpose backbone primitive, so a model built on it inherits whatever biases its training data encode, and nothing in the operator mitigates them. Detection and segmentation, two of the tasks it is evaluated on, are also building blocks of surveillance systems; the operator adds no capability specific to identifying people, but nothing in it prevents that use either. The authors declare no conflict of interest.

\subsection*{Reproducibility statement}
\Cref{sec:formulation,sec:arch} define the mixing operation and the three backbone configurations. We use the standard splits of ImageNet-1K, COCO, and ADE20K. The kernel-generator comparisons in \cref{fig:kswap} use the same \model-T backbone and training recipe. The captions of \cref{fig:scaling,fig:resolution} specify the hardware, batch sizes, and numerical precision for the timing measurements. All source code will be released upon acceptance.

\subsection*{Acknowledgments}
This work is supported in part by the National Science and Technology Innovation 2030 Major Program (2025ZD0219400), the National Natural Science Foundation of China (62376009), the State Key Lab of General AI at Peking University, the PKU-BingJi Joint Laboratory for Artificial Intelligence, the Wuhan Major Scientific and Technological Special Program (2025060902020304), the Hubei Embodied Intelligence Foundation Model Research and Development Program, and the National Comprehensive Experimental Base for Governance of Intelligent Society, Wuhan East Lake High-Tech Development Zone.

\bibliography{reference_header,references}
\bibliographystyle{iclr2027_conference}

\end{document}